\pdfoutput=1
\documentclass[conference]{IEEEtran}
\IEEEoverridecommandlockouts

\usepackage{cite}
\usepackage{amsmath,amssymb,amsfonts}
\usepackage{algorithmic}
\usepackage{graphicx}
\usepackage{textcomp}
\usepackage{float}
\usepackage{xcolor}
\usepackage{fancyhdr}
\usepackage[hidelinks]{hyperref}
\fancypagestyle{firstpage}{
  \fancyhf{}

  \fancyfoot[C]{\scriptsize\parbox{\textwidth}{\centering Accepted to the 2026 International Conference on AI-Enabled Smart Solutions for Industry, Governance, Healthcare, and Sustainable Development (AISIGH--SD 2026).\\ \copyright{} 2026 IEEE. Personal use of this material is permitted. Permission from IEEE must be obtained for all other uses, in any current or future media, including reprinting/republishing this material for advertising or promotional purposes, creating new collective works, for resale or redistribution to servers or lists, or reuse of any copyrighted component of this work in other works.}}
}
\def\BibTeX{{\rm B\kern-.05em{\sc i\kern-.025em b}\kern-.08em
    T\kern-.1667em\lower.7ex\hbox{E}\kern-.125emX}}
\begin{document}

\title{HyMFU-Net: Fuzzy Uncertainty-Aware Hybrid Feature Fusion for Multispectral Classification}

\author{
\IEEEauthorblockN{Kamalesh Panda}
\IEEEauthorblockA{
\textit{School of Computer Engineering} \\
\textit{KIIT Deemed to be University} \\
Bhubaneswar, Odisha, India \\
kamaleshpanda07@gmail.com}
\and
\IEEEauthorblockN{Adyasa Patnaik}
\IEEEauthorblockA{
\textit{School of Computer Engineering} \\
\textit{KIIT Deemed to be University} \\
Bhubaneswar, Odisha, India \\
adyasapatnaik1508@gmail.com}
\and

\IEEEauthorblockN{Soumya Ranjan Nayak}
\IEEEauthorblockA{
\textit{School of Computer Engineering} \\
\textit{KIIT Deemed to be University} \\
Bhubaneswar, Odisha, India \\
nayak.soumya17@gmail.com}
}

\maketitle
\thispagestyle{firstpage}

\begin{abstract}
Accurate land-use and land-cover classification from satellite imagery supports a range of environmental monitoring tasks. Models that rely on a single feature representation may struggle to capture the diverse spatial and spectral patterns present in multispectral data. We propose a hybrid, multi-branch architecture that addresses this limitation. A ResNet-50 convolutional network and a Swin-Tiny transformer jointly extract global features, which are fused into a joint representation. Three specialized branches process the input in parallel: a morphological branch captures structural patterns, a graph attention network models relationships among SLIC superpixels, and a learnable wavelet branch extracts frequency information. Each specialized branch output is modulated by an independent learned sigmoid gate before being combined with the global representation. Monte Carlo Dropout provides predictive uncertainty estimates, which are passed along with the combined features to a fuzzy classification layer with 32 rules and Gaussian, Sigmoid, and Triangular membership functions. Evaluated on the 13-band EuroSAT multispectral dataset, the proposed model achieves an overall accuracy of 98.42\%. These results indicate the potential of combining complementary feature representations with uncertainty-aware classification for satellite image classification.
\end{abstract}


\section{Introduction}
Satellite remote sensing provides an effective means of monitoring the Earth's surface, with land-use and land-cover (LULC) classification supporting applications such as environmental monitoring, agriculture, urban planning, and resource management \cite{b1}, \cite{b2}. The growing availability of multispectral imagery, particularly from Sentinel-2, has enabled efficient and large-scale mapping. However, accurately separating classes with similar spectral characteristics and spatial patterns remains a significant challenge. Multispectral imagery captures surface reflectance across multiple wavelength bands, providing richer information than conventional RGB images. The EuroSAT dataset, which comprises 27,000 geo-referenced Sentinel-2 patches across 10 LULC classes and 13 spectral bands, is widely utilized for analysing land-cover classification methods.

Convolutional neural networks (CNNs) are effective at capturing local spatial features of image content, and residual architectures are particularly useful in this regard, with ResNet \cite{b3} being a prominent example. However, their limited receptive fields may restrict the modelling of long-range spatial dependencies. This limitation is addressed by Transformer-based architectures, such as the Swin Transformer \cite{b4}, \cite{b5}. Recent hybrid techniques further exhibit that combining CNN-based local features with transformer-based contextual representations can deliver more productive and discriminative feature representations across different domains \cite{b6}, \cite{b7}.

Specialized representations can extract complementary attributes of land-cover scenes. Morphological techniques focus on distinguishing boundaries and structural patterns, whereas SLIC-based region graphs with Graph Attention Networks (GATs) capture spatial dependencies among coherent regions \cite{b8}, \cite{b9}. The multi-scale frequency information that may be overlooked by standard convolutional features is documented by wavelet decomposition\cite{b10}. Collectively, these branches contribute complementary spatial, structural, and frequency cues to enhance the backbone representations.

An adaptive fusion method is presented in order to regulate the contribution of specialized features, which have different degrees of importance across scenes. The morphological, graph-based, and wavelet branches are individually regulated using learned sigmoid gates, which enables each branch to be selectively boosted or impeded according to the input. The final gated features are then integrated with the global representation through element-wise addition to form the final feature representation.

In remote sensing, reliable confidence estimates are essential when classification results are used for environmental monitoring and resource management. HyMFU-Net employs MC Dropout \cite{b11} to estimate predictive uncertainty and integrates a fuzzy classification layer with learnable membership functions \cite{b12} to address ambiguity in feature patterns and class boundaries. The framework combines ResNet-50 and Swin-Tiny for global feature learning with independently gated morphological, graph, and wavelet branches for complementary representations. On the held-out EuroSAT test set of 4,050 samples, HyMFU-Net achieved an overall accuracy of 98.42\%.

This paper is organized as follows: Section~\ref{sec:related_work} reviews the related work. Section~\ref{sec:materials_methods} describes the materials and methods. Section~\ref{sec:experimental_setup} presents the experimental setup. Section~\ref{sec:results_discussion} reports the results and discussion.
Finally, Section~\ref{sec:conclusion} concludes the paper and outlines directions for future work.

\section{Related Work}
\label{sec:related_work}
In remote sensing image analysis, deep learning method is widely used. Zhu et al. \cite{b2} gave an overview of the applications of deep learning for various tasks such as scene classification, object detection, and semantic segmentation. LULC classification is also one of the significant applications, especially due to the growing amount of multispectral data from satellite. Helber et al. \cite{b1} presented EuroSAT, consisting of 27,000 image patches from 10 land-cover classes extracted from Sentinel-2 imagery across the entire spectral range of 13 bands. It has thus been extensively adopted as a test set for assessing land-cover classification methods. The EuroSAT study also showed that deep CNNs could be effectively used for this dataset to perform classification \cite{b1}.

He et al. \cite{b3} proposed ResNet to train deep convolutional networks with ease through the incorporation of residual connections. These shortcut connections enable the network to learn residual mappings rather than learning the whole transformation directly. This architecture enabled the training of very deep networks and drove the wide adoption of ResNet for recognition of images. ResNet can be used to extract the spatial patterns of images from remote sensing at different levels.

Dosovitskiy et al. \cite{b4} demonstrated that pure self-attention (ViT) models effectively capture global relationships across images. However, original ViTs incur quadratic computational costs. The Swin Transformer \cite{b5} addressed this via a hierarchical architecture computing self-attention within local shifted windows, yielding multi-scale features with linear complexity. The complementary nature of CNN local feature extraction and Transformer contextual modeling motivates our dual-backbone design.

Representing an image as a graph of regions offers an alternative to the regular grid structure assumed by CNNs. The SLIC algorithm \cite{b8} divides an image into compact, and near - uniform superpixels by clustering pixels according to feature similarity and spatial proximity. These superpixels serve as perceptually meaningful nodes that reduce computational cost while preserving region boundaries. Once a graph is constructed from superpixel nodes, Graph Attention Networks \cite{b9} can be used to learn relationships among them. GATs compute attention coefficients between neighboring nodes, allowing each node to aggregate information from its neighbors with learned importance weights. This attention-based aggregation is well suited to image regions of varying size and content, where the relevance of spatial neighbors is not uniform. In the remote sensing setting, such graph-based processing can capture inter-region spatial relationships that pixel-level or patch-level methods may overlook.

Mallat \cite{b10} has introduced a formal framework called wavelet-based multiresolution analysis that allows the decomposition of signals into components of various scales and orientations. The discrete wavelet transform extracts the low-frequency structure and high-frequency edge or texture of an image at the same time. While the spatial-domain features obtained by the learned convolutional filters are useful for various tasks, the wavelet coefficients provide a complementary frequency-domain view, which can capture multiscale textural and spatial changes that are more likely to be less salient in learned convolutional filter responses. Wavelet representation in addition to spatial features thus can provide a more comprehensive feature set for classification.

Estimating predictive uncertainty is important for applications where classification errors carry practical consequences. Gal and Ghahramani \cite{b11} showed that applying dropout at inference time and performing multiple stochastic forward passes (Monte Carlo Dropout) provides an approximation to Bayesian inference in deep networks. The variance across these passes serves as an estimate of model uncertainty for each prediction, identifying inputs where the model is less confident. Separately, fuzzy reasoning systems \cite{b12} offer a mathematical framework for representing gradual or partial class membership. The Takagi-Sugeno fuzzy model \cite{b12} uses membership functions and fuzzy rules to map inputs to outputs, accommodating situations where class boundaries are not sharply defined. In remote sensing, where mixed pixels and transitional land-cover zones are common, combining uncertainty estimation with fuzzy classification provides a mechanism for handling predictions that do not fit cleanly into a single category.

These complementary methods—spatial CNNs, contextual Transformers, region-level graphs, multiresolution wavelets, MC Dropout uncertainty, and fuzzy logic—motivate their investigation within a unified framework. Accordingly, this work integrates these representations into a single end-to-end architecture evaluated on the EuroSAT benchmark.

\section{Materials and Methods}
\label{sec:materials_methods}
\subsection{Dataset and Preprocessing}
\begin{figure}[htbp]
\centerline{\includegraphics[width=\columnwidth]{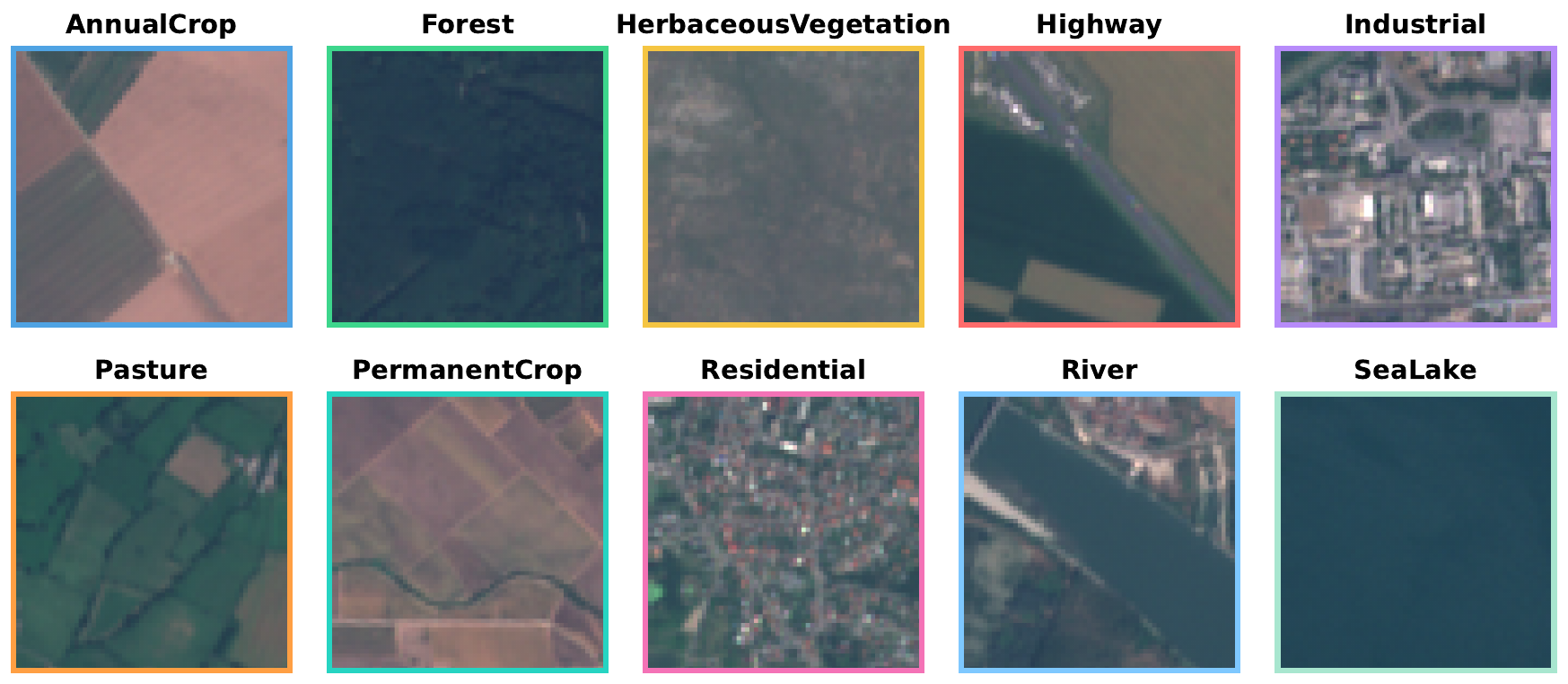}}
\caption{Sample images from the 10 land-cover classes of the 13-band EuroSAT multispectral dataset.}
\label{fig:eurosat_samples}
\end{figure}

The experiments are performed with EuroSAT multispectral dataset \cite{b1} comprising 27,000 geo-referenced image patches from Sentinel-2 satellite imagery. The spatial size of each patch is 64x64 pixels and all 13 spectral bands of Sentinel-2 (visible wavelengths to short-wave infrared) are stored in each patch. The dataset includes data for 10 LULC sample classes (AnnualCrop, Forest, HerbaceousVegetation, Highway, Industrial, Pasture, PermanentCrop, Residential, River, and SeaLake) as illustrated in Fig.~\ref{fig:eurosat_samples}.

This dataset has been initially divided into training, validation and test sets by the stratified random sampling method, setting the random seed to 42 for reproducibility. The split ratio is 70:15:15, which means that there are 18,900 training samples, 4,050 validation samples, and 4,050 test samples were made for the experimental setup. The original class distribution is retained for all three subsets when stratification is used. Each 13-band image is loaded as a floating-point array and normalized using per-band z-score standardization. To inhibit information leakage from the validation and test sets, the band-wise mean and standard deviation are calculated primarily from the training set. For a given image $x$ with band index $b$, the normalized value is calculated as shown in Eq.~(\ref{eq:normalization}). 
\begin{equation}
\hat{x}_b = \frac{x_b - \mu_b}{\sigma_b + \epsilon}
\label{eq:normalization}
\end{equation}

where $\mu_b$ and $\sigma_b$ are the training-set mean and standard deviation for band $b$, and $\epsilon = 10^{-8}$ is a small constant for numerical stability. After normalization, pixel values are clipped to the range $[-5, 5]$ to suppress extreme outliers.

During training phase, spatial data augmentation is applied using the full dihedral group D4, which consists of eight isometric transformations: the identity, horizontal reflection, vertical reflection, rotations by 90°, 180°, and 270°, and the two remaining compositions of a reflection with a 90° rotation. One transformation is selected uniformly at random for each training sample. All rotations use nearest-neighbor interpolation to avoid introducing interpolation artifacts and to preserve the original ground sample distance. Augmentation is applied only to the training set; validation and test images are used without any spatial transformation.

\begin{figure*}[!t]
    \centering
    \includegraphics[
        width=0.95\textwidth,
        height=0.26\textheight
    ]{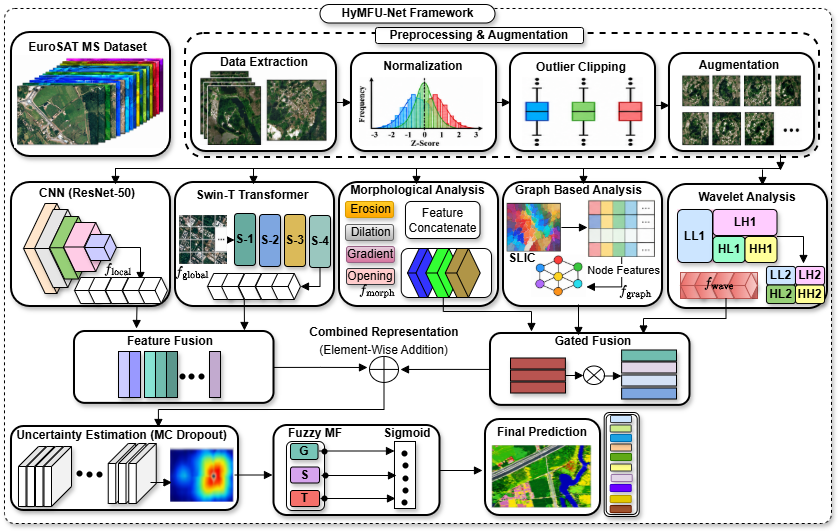}
    \caption{Overall proposed HyMFU-Net architecture for multispectral LULC classification.}
    \label{fig:architecture}
\end{figure*}

\subsection{Dual Backbone Architecture}
The overall architecture of the proposed framework is illustrated in Fig.~\ref{fig:architecture}. The model employs two complementary backbone networks to extract both local and global features from the 13-band multispectral image data. The CNN branch uses a ResNet-50 architecture for hierarchical spatial feature extraction, and a vision transformer (Swin-Tiny) is used for contextual representation learning. Both backbones receive the same preprocessed input tensor of shape $13 \times 64 \times 64$ and operate in parallel.

The ResNet-50 \cite{b3} architecture is initialized with ImageNet-pretrained weights. Since the original ResNet-50 expects a 3-channel RGB input, the first convolutional layer is replaced with a new layer that accepts 13 input channels while preserving the kernel size ($7 \times 7$), stride and, padding of the original. The pretrained weights are transferred by averaging the original 3-channel weights along the input-channel dimension and replicating the result across all 13 channels, scaled by a factor of $3/13$ to maintain the expected activation magnitude. To retain low-level features learned from ImageNet, the first convolutional layer, the batch normalization layer, and the first two residual stages (layer1 and layer2) are frozen during training. The classification head of ResNet-50 is removed and replaced with an identity mapping, so that the network operates as a feature extractor with features like edges, textures, and structural patterns at progressively larger receptive fields. The output is a 2048-dimensional feature vector per sample, denoted $\mathbf{f}_{\text{local}}$, with feature vectors as $\mathbf{f}_{\text{local}} \in \mathbb{R}^{2048}$.

The Transformer branch uses a Swin-Tiny \cite{b5} model instantiated via the \textit{timm} library with ImageNet-pretrained weights. Similar to the CNN branch, the patch embedding projection layer is modified from 3 input channels to 13 using the same weight-averaging and scaling strategy. The positional embeddings are resized to accommodate the $64 \times 64$ input resolution, which differs from the default $224 \times 224$ training resolution. The classification head is removed, and global average pooling is applied over the spatial token outputs to produce a 768-dimensional feature vector per sample, denoted $\mathbf{f}_{\text{global}}$, with feature vectors as $\mathbf{f}_{\text{global}} \in \mathbb{R}^{768}$. It uses a shifted-window self-attention mechanism, capturing longer-range contextual dependencies and relationships between spatially distant regions.

\subsection{Feature Fusion}
\label{sec:feature_fusion}
The CNN and Transformer backbones produce feature vectors of different dimensionalities: $\mathbf{f}_{\text{local}} \in \mathbb{R}^{2048}$ from ResNet-50 and $\mathbf{f}_{\text{global}} \in \mathbb{R}^{768}$ from Swin-Tiny. To obtain a unified representation, the two vectors are concatenated along the feature dimension and passed through a two-layer projection network with layer normalization, GELU activation, and dropout (p = 0.1). The first linear layer projects the concatenated 2816-dimensional input to 1024 dimensions, and the second projects to 512 dimensions. The resulting vector $\mathbf{f}_{\text{fused}} \in \mathbb{R}^{512}$ serves as the global feature representation. This representation also acts as a skip connection, being added to the gated fusion output in a later stage.
\subsection{Morphological Analysis}
\label{sec:morphological}
The morphological branch extracts structural and boundary information directly from the 13-band input image using differentiable approximations of classical morphological operations. Fuzzy erosion computes a soft minimum over a local $k \times k$ neighborhood using the log-sum-exp formulation:
\begin{equation}
\hat{e}(x) = -\frac{1}{\beta_e} \log \sum_{p \in \mathcal{N}} \exp(-\beta_e \cdot x_p)
\label{eq:erosion}
\end{equation}
where $\mathcal{N}$ is the set of positions within the kernel, and $\beta_e$ is a learnable sharpness parameter clamped to $[1, 50]$. Fuzzy dilation is computed analogously using a soft maximum with its own learnable parameter $\beta_d$.
The module computes four feature maps: erosion, dilation, morphological gradient (dilation minus erosion), and opening (dilation applied after erosion). These maps, each of shape $[B, 13, 64, 64]$, are concatenated to form a $[B, 52, 64, 64]$ tensor, processed by a three-layer convolutional network (64, 128, 256 channels) with batch normalization and GELU, followed by global average pooling and a fully connected layer to produce $\mathbf{f}_{\text{morph}} \in \mathbb{R}^{512}$.
\subsection{Graph-Based Analysis}
\label{sec:graph}
\begin{figure}[htbp]
    \centering
    \includegraphics[width=\columnwidth]{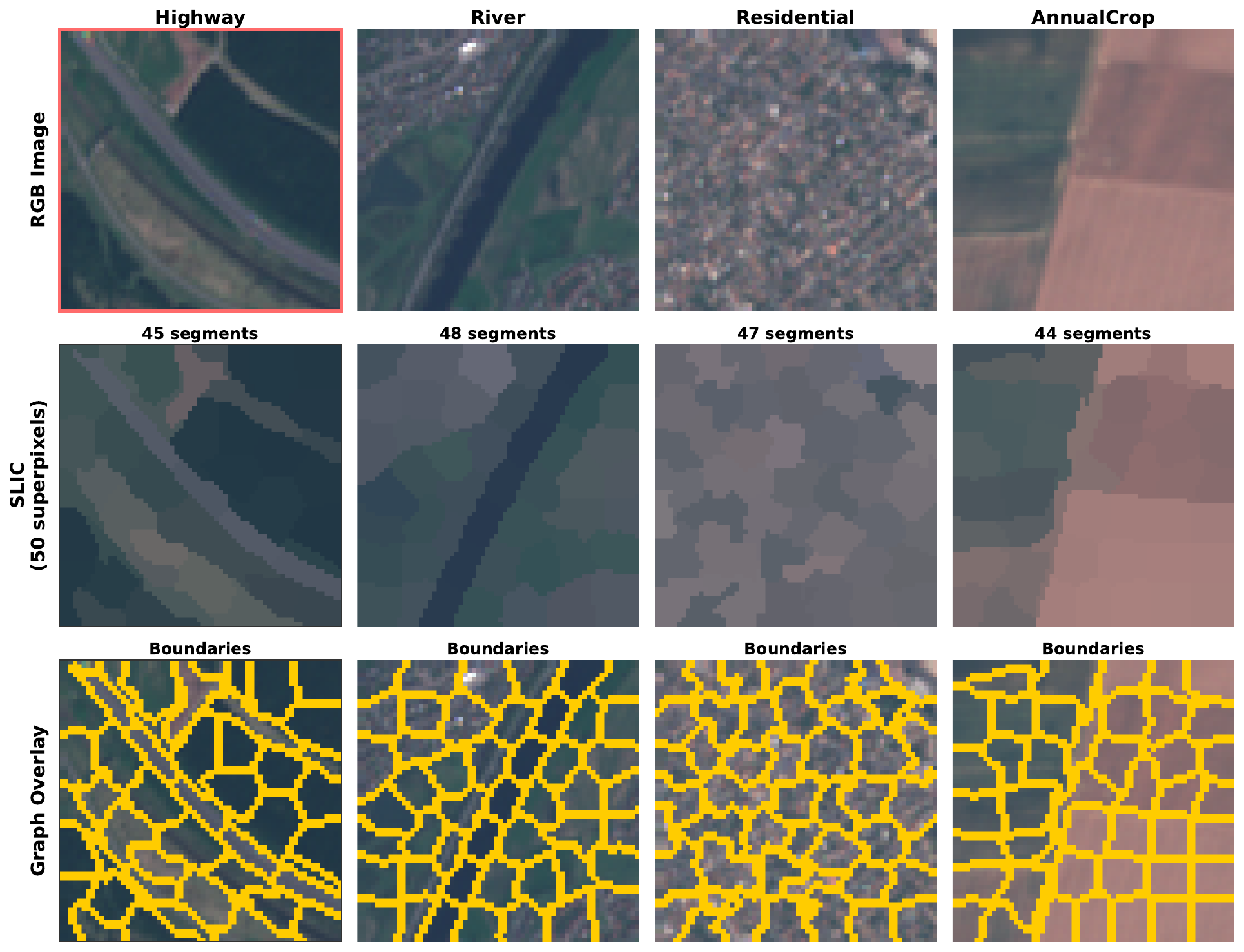}
    \caption{Example of SLIC superpixel segmentation applied to EuroSAT RGB composites, converting spatial regions into graph nodes.}
    \label{fig:slic_superpixels}
\end{figure}

The graph branch models spatial relationships among image regions by constructing a graph from superpixel segmentations. For each input image, the SLIC algorithm \cite{b8} is applied to a normalized RGB composite (bands B4, B3, B2) to partition the image into approximately 50 superpixels as illustrated in Fig.~\ref{fig:slic_superpixels}. Each superpixel becomes a node whose feature vector is the mean of all 13 band values across its constituent pixels. Edges connect spatially adjacent superpixels via 4-connectivity, and the graph is made undirected.
The graph is processed through two GAT layers \cite{b9}. The first layer uses 4 attention heads with 64 features per head (concatenated to 256 dimensions), and the second uses a single head producing 128 dimensions. Both layers use GELU activation and dropout (p = 0.1). Global mean pooling aggregates node representations into a graph-level vector, which is projected to $\mathbf{f}_{\text{graph}} \in \mathbb{R}^{512}$ via a linear layer with layer normalization. During training, graphs are constructed on the fly after augmentation; for validation and test data, precomputed graphs are cached.
\subsection{Wavelet-Based Analysis}
The wavelet branch uses a Learnable Discrete Wavelet Transform (LDWT) to capture multiresolution spatial and textural information. Based on the Mallat decomposition scheme \cite{b10}, each transform level produces four subbands — one approximation and three detail components. The filters start with Haar wavelet coefficients but are not fixed; they are updated during training. 
Two levels of decomposition are applied. The first level operates on the $13 \times 64 \times 64$ input, producing 52 subbands at $32 \times 32$. The detail subbands are average-pooled to $16 \times 16$, while the approximation subband undergoes a second decomposition at $16 \times 16$. The outputs are concatenated to $[B, 91, 16, 16]$, then processed by a convolutional projection (128 and 256 channels), global average pooling, and a fully connected layer to produce $\mathbf{f}_{\text{wave}} \in \mathbb{R}^{512}$.
\subsection{Gated Fusion}
\label{sec:gated_fusion}
The morphological, graph, and wavelet outputs are combined through a learned gating mechanism. Their feature vectors are concatenated into a single 1536-dimensional vector, which is fed into a small gate network — a linear projection to 256 dimensions, followed by ReLU and dropout, and a final linear layer with sigmoid activation — to produce three scalar gate weights, as given in Eq.~(\ref{eq:gates}).
\begin{equation}
\mathbf{g} = \sigma\!\left(W_g^{(2)}\;\text{ReLU}\!\left(W_g^{(1)}\;[\mathbf{f}_{\text{morph}} \| \mathbf{f}_{\text{graph}} \| \mathbf{f}_{\text{wave}}]\right)\right)
\label{eq:gates}
\end{equation}
where $\mathbf{g} = [g_1, g_2, g_3] \in [0,1]^3$. Sigmoid is used rather than softmax because the three branches are not mutually exclusive. Each branch output is scaled by its corresponding gate, and the weighted sum is projected through a linear layer with layer normalization and GELU to produce $\mathbf{f}_{\text{spec}} \in \mathbb{R}^{512}$. The final combined representation is obtained via element-wise addition with the global feature as formulated in Eq.~(\ref{eq:combined}).
\begin{equation}
\mathbf{f}_{\text{combined}} = \mathbf{f}_{\text{spec}} + \mathbf{f}_{\text{fused}}
\label{eq:combined}
\end{equation}
\subsection{Uncertainty Estimation}
\label{sec:uncertainty}
To estimate predictive uncertainty, Monte Carlo (MC) Dropout \cite{b11} is adopted. 
The combined feature vector goes through a classification head — a linear projection 
from 512 to 256 dimensions with GELU activation and dropout ($p = 0.3$), followed by 
a final 256$\to$10 linear layer. Unlike standard inference, dropout stays active at 
test time, and $T = 20$ stochastic forward passes are run. The mean of those softmax 
outputs gives the predictive distribution in Eq.~(\ref{eq:mc_dropout}), and normalized 
entropy is then used to get the uncertainty score in Eq.~(\ref{eq:entropy}).
\begin{equation}
\bar{\mathbf{p}} = \frac{1}{T}\sum_{t=1}^{T}\text{softmax}(\mathbf{h}_t)
\label{eq:mc_dropout}
\end{equation}
\begin{equation}
u = \frac{-\sum_{c=1}^{C}\bar{p}_c\log\bar{p}_c}{\log C}
\label{eq:entropy}
\end{equation}
where $C = 10$, which keeps $u$ in $[0, 1]$ — values close to 0 mean high confidence. 
During training, a single pass is used instead and uncertainty is derived from those logits.
\subsection{Fuzzy Classification Layer}
\label{sec:fuzzy}
The fuzzy inference layer, inspired by the Takagi-Sugeno framework \cite{b12}, handles 
the final classification. It takes $\mathbf{f}_{\text{combined}} \in \mathbb{R}^{512}$ 
along with the uncertainty estimate $u$ as inputs. There are 32 rules in total, with 
three types of learnable membership functions. The Gaussian form for rule $r$ is given 
in Eq.~(\ref{eq:gaussian}).
\begin{equation}
\mu_r^G = \exp\!\left(-\frac{\|\mathbf{f} - \mathbf{c}_r\|^2}{2(\tilde{\sigma}_r)^2}\right), \quad \tilde{\sigma}_r = \sigma_r(1 + \alpha \cdot u)
\label{eq:gaussian}
\end{equation}
The Sigmoid and Triangular membership functions follow a similar structure, where the 
effective width gets modulated by $u$ through a learnable coefficient $\alpha$ — so 
when the model is less sure, the membership functions widen accordingly.
 The rule centers, width parameters, and $\alpha$ coefficients are all learnable.
The membership outputs from all three types ($32 \times 3 = 96$ values) are concatenated and passed through a linear classifier to produce the final 10-class logits. The model is trained with a hybrid loss using Eq.~(\ref{eq:loss}).
\begin{equation}
\mathcal{L} = \text{CE}(\hat{\mathbf{y}}_{\text{fuzzy}},\; y) + \lambda \cdot \text{CE}(\hat{\mathbf{y}}_{\text{mc}},\; y)
\label{eq:loss}
\end{equation}
where $\hat{\mathbf{y}}_{\text{fuzzy}}$ and $\hat{\mathbf{y}}_{\text{mc}}$ are the fuzzy and MC head logits, $y$ is the ground-truth label, and $\lambda = 0.5$. The auxiliary loss ensures that the MC head learns meaningful predictions, producing informative uncertainty estimates for the fuzzy layer.

\section{Experimental Setup}
\label{sec:experimental_setup}
The proposed framework was implemented using PyTorch 2.12.1, with PyTorch Geometric 2.8.0 and timm 1.0.27 for graph-based processing and the Swin-Tiny backbone, respectively. Rasterio 1.4.4 and scikit-image 0.25.2 were used for multispectral image handling and SLIC segmentation, while CUDA supported full training and Apple MPS was used for local development and prototyping.
\subsection{Training Configuration}
\label{sec:training_config}
The dataset was split into three sets: training (70\%), validation (15\%), and test (15\%) sets, using stratified random sampling with the fixed random seed of 42, while maintaining the class distribution across all three sets. An end-to-end training was performed for 40 epochs using a batch size of 16 for the model. Three separate learning rates were assigned to different parts of the network. The ResNet-50 and Swin-Tiny backbones used $1 \times 10^{-5}$, the mid-level branches (feature fusion, morphological, graph, and wavelet modules) used $5 \times 10^{-5}$, and the classification heads (gated fusion, MC dropout head, and fuzzy layer) used $1 \times 10^{-4}$. This arrangement allows the pretrained backbone weights to be fine-tuned slowly while the newly initialized components train at a faster rate. The optimizer was AdamW with weight decay $1 \times 10^{-4}$. A cosine annealing schedule was used for the learning rate, preceded by a 3-epoch linear warmup. Gradient norms were clipped to a maximum of 1.0. The training objective combines two cross-entropy terms as illustrated in Eq.~(\ref{eq:loss}).

\subsection{Evaluation Metrics}
\label{sec:evaluation_metrics}
The proposed model was evaluated through a series of experiments, including baseline comparison, ablation analysis, and gated-activation evaluation, to understand the effectiveness of its key components. Cohen’s Kappa ($\kappa$) and Macro F1-score were considered along with the test accuracy, while a row-normalized confusion matrix was used to examine class-wise prediction errors. In addition, computational complexity and comparison with state-of-the-art (SOTA) methods were performed to assess the model’s efficiency and performance relative to existing approaches.
\subsection{Baseline and Ablation Models}
\label{sec:ablation_models}
An ablation study was performed to quantify the contribution of each HyMFU-Net component, with all variants trained under identical data splits, hyperparameters, and epochs. The baseline uses ResNet-50 adapted for 13-channel multispectral input, followed by Swin-Tiny for complementary local–global feature learning. Morphological, graph, and wavelet branches were then added and initially fused by direct concatenation. Next, sigmoid-based gated fusion with a global skip connection was introduced for adaptive feature integration. The final HyMFU-Net further incorporates an MC Dropout uncertainty head and fuzzy classifier to improve prediction under uncertainty.

\section{Results and Discussion}
\label{sec:results_discussion}
\subsection{Overall Classification Performance}
\label{sec:overall_performance}
\begin{figure}[htbp]
    \centering
    \includegraphics[width=\columnwidth]{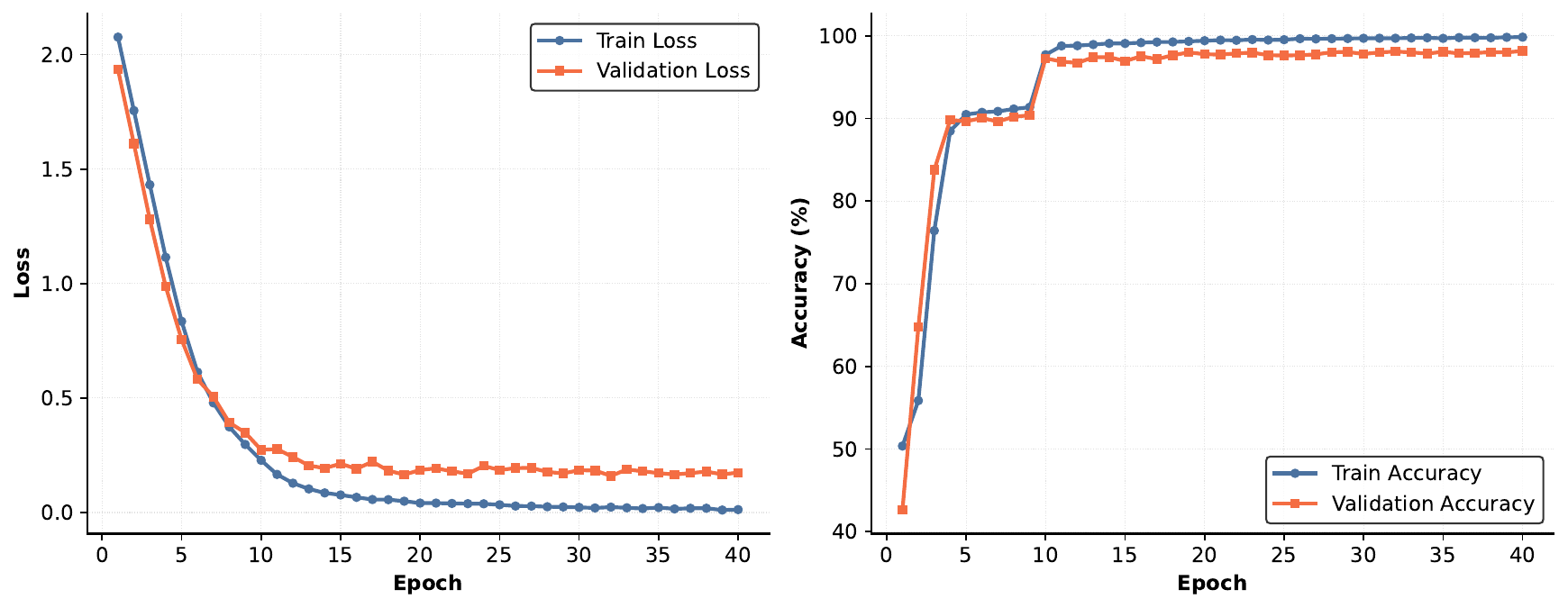}
    \caption{Training and validation loss (left) and accuracy (right) of the proposed HyMFU-Net}
    \label{fig:training_history}
\end{figure}

The proposed HyMFU-Net achieved an Overall Accuracy of 98.42\%, with a Cohen’s $\kappa$ of 0.9824 and Macro F1-score of 98.33\% on the held-out EuroSAT test set. SeaLake and Forest achieved the highest F1-scores ($>99.4\%$)., while Pasture (96.6\%) and Highway (97.0\%) were comparatively more challenging. The training loss decreased steadily over 40 epochs without evident overfitting, supported by differential learning rates and MC Dropout regularization, as illustrated in Fig.~\ref{fig:training_history}.

\subsection{Backbone Comparison}
\label{sec:backbone_comparison}
To select a suitable dual-backbone configuration for HyMFU-Net, different CNN and Transformer architectures were systematically evaluated. Standalone backbones were first compared to establish baseline performance, as presented in Table~\ref{tab:backbone_comparison}. Next, different Transformer backbones were assessed with ResNet-50, followed by CNN evaluation with a fixed Swin-Tiny backbone, as summarized in Table~\ref{tab:transformer_comparison} and Table~\ref{tab:cnn_comparison}. Among the evaluated combinations, ResNet-50 + Swin-Tiny achieved the highest accuracy of 98.42\% and was selected for HyMFU-Net based on its effective feature fusion and lower inference latency compared with DenseNet-121 + Swin-Tiny, which achieved 98.07\%.
\begin{figure*}[!t]
\centering
\includegraphics[width=0.85\textwidth]{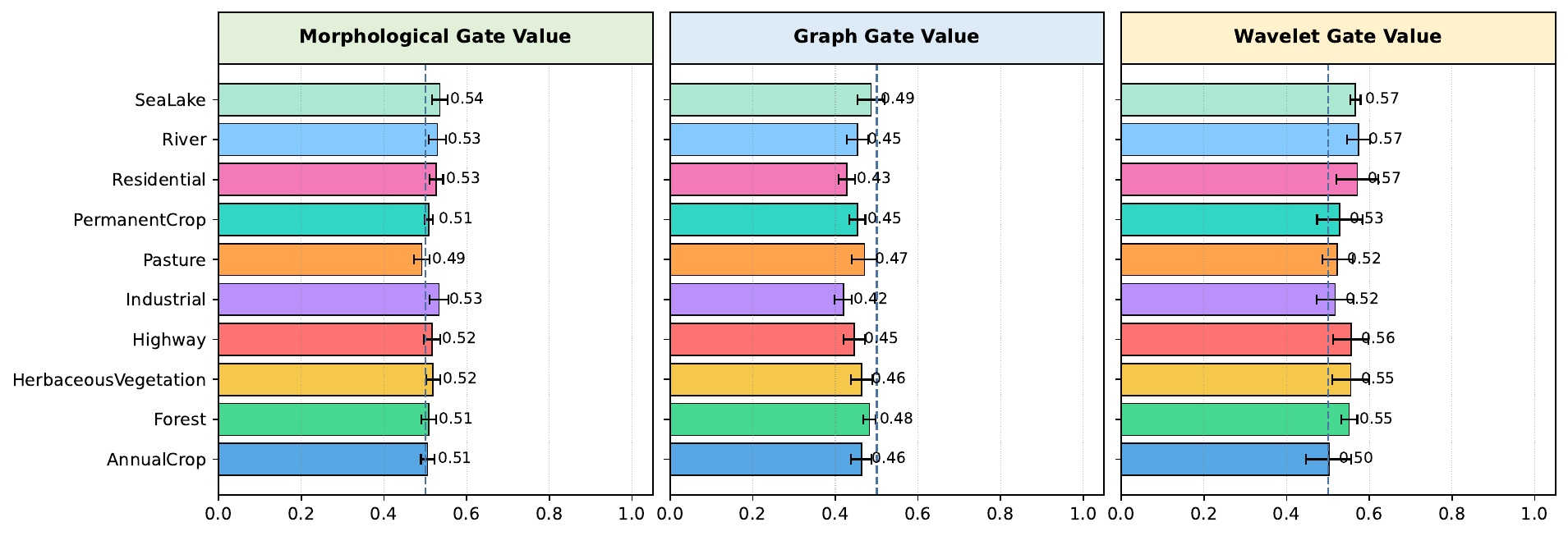}
\caption{Average gate activations across EuroSAT land-cover classes for adaptive selection of Morphological, Graph, and Wavelet features.}
\label{fig:gate_values}
\end{figure*}

\begin{table}[htbp]
\centering
\caption{Standalone performance comparison of CNN and Transformer backbones.}
\label{tab:backbone_comparison}

\begin{tabular}{|l|c|c|c|c|}
\hline
\textbf{Backbone} & \textbf{Type} & \textbf{Acc. (\%)} & \textbf{F1 (\%)} & \textbf{AUC} \\ \hline

VGG-16 \cite{b13} & CNN & 94.20 & 94.01 & 0.993 \\ \hline

DenseNet-121 \cite{b14} & CNN & 96.74 & 96.64 & 0.993 \\ \hline

ResNet-50 \cite{b3} & CNN & 96.27 & 96.17 & 0.998 \\ \hline

MobileNetV2 \cite{b15} & CNN & 96.23 & 96.16 & 0.978 \\ \hline

EfficientNet-B0 \cite{b16} & CNN & 96.14 & 96.18 & 0.998 \\ \hline

ViT-S/16 \cite{b4,b17} & Trans. & 96.93 & 96.94 & 0.998 \\ \hline

DeiT-Small \cite{b17} & Trans. & 94.37 & 94.20 & 0.996 \\ \hline

PVT-Tiny \cite{b18} & Trans. & 95.43 & 95.29 & 0.996 \\ \hline

MobileViT-S \cite{b19} & Trans. & 97.13 & 97.09 & 0.996 \\ \hline

Swin-Tiny \cite{b5} & Trans. & 98.02 & 97.93 & 0.994 \\ \hline

\textbf{HyMFU-Net} & \textbf{Proposed} & \textbf{98.42} & 
\textbf{98.33} & \textbf{0.997} \\ \hline

\end{tabular}
\end{table}

\begin{table}[htbp]

\centering

\caption{Performance comparison of alternative Transformer backbones with ResNet-50 fixed.}

\label{tab:transformer_comparison}

\begin{tabular}{|l|c|c|c|c|}

\hline

\textbf{Model} & \textbf{Acc. (\%)} & \textbf{Prec. (\%)} & \textbf{Rec. (\%)} & \textbf{F1 (\%)} \\ \hline

ViT-S/16 & 97.34 & 97.35 & 97.33 & 97.34 \\ \hline

DeiT-Small & 97.02 & 97.01 & 97.02 & 97.02 \\ \hline

PVT-Tiny & 98.12 & 98.11 & 98.10 & 98.11 \\ \hline

MobileViT-S & 97.66 & 97.69 & 97.66 & 97.67 \\ \hline

\textbf{HyMFU-Net} & \textbf{98.42} & \textbf{98.39} & \textbf{98.28} & \textbf{98.33} \\ \hline

\end{tabular}

\end{table}

\begin{table}[htbp]

\centering

\caption{Performance comparison of alternative CNN backbones with Swin-Tiny Fixed.}

\label{tab:cnn_comparison}

\begin{tabular}{|l|c|c|c|c|}

\hline

\textbf{Model} & \textbf{Acc. (\%)} & \textbf{Prec. (\%)} & \textbf{Rec. (\%)} & \textbf{F1 (\%)} \\ \hline

VGG-16 & 97.78 & 97.68 & 97.67 & 97.67 \\ \hline

DenseNet-121 & 98.07 & 98.08 & 97.92 & 98.00 \\ \hline

MobileNetV2 & 98.12 & 98.11 & 98.08 & 98.09 \\ \hline

EfficientNet-B0 & 97.98 & 97.95 & 97.96 & 97.95 \\ \hline

\textbf{HyMFU-Net} & \textbf{98.42} & \textbf{98.39} & \textbf{98.28} & \textbf{98.33} \\ \hline

\end{tabular}

\end{table}

\subsection{Comparison with Existing Methods}
\label{sec:sota_comparison}
The proposed HyMFU-Net was compared with existing baseline models reported for the EuroSAT dataset, as summarized in Table~\ref{tab:sota_comparison}. HyMFU-Net outperformed the compared approaches, benefiting from its specialized feature branches and uncertainty-aware fuzzy classification for improved representation and prediction reliability.
\begin{table*}[htbp]
\centering
\caption{Performance comparison of the proposed HyMFU-Net with state-of-the-art methods on the EuroSAT dataset.}
\label{tab:sota_comparison}
\renewcommand{\arraystretch}{1.3}
\begin{tabular}{|l|c|c|c|c|c|c|c|}
\hline
\textbf{Method [Ref]} & \textbf{Year} & \textbf{Bands} & \textbf{Accuracy (\%)} & \textbf{F1 (\%)} & \textbf{Precision (\%)} & \textbf{Recall (\%)} & \textbf{Params (M)} \\ \hline
ViT\cite{b20} & 2023 & 13-MS & 95.50 & 96.70 & 96.70 & 96.40 & --- \\ \hline
CNN + SHAP\cite{b21} & 2023 & 13-MS & 94.72 & 93.91 & 93.73 & 94.10 & 1.87 \\ \hline
EfficientNet-B0\cite{b22} & 2025 & 13-MS & 98.10 & 98.00 & 98.20 & 98.00 & 5.30 \\ \hline
AQ-VGG19\cite{b23} & 2025 & 13-MS & 96.06 & --- & --- & --- & 12.00 \\ \hline
Enhanced EfficientNet\cite{b24} & 2025 & 3-RGB & 97.57 & 95.50 & 96.00 & 95.00 & 5.30 \\ \hline
Swin-T\cite{b25} & 2024 & 3-RGB & 98.28 & 98.28 & 98.33 & 98.23 & 49.73 \\ \hline
\textbf{HyMFU-Net (Proposed)} & \textbf{2026} & \textbf{13-MS} & \textbf{98.42} & \textbf{98.33} & \textbf{98.39} & \textbf{98.28} & \textbf{56.36} \\ \hline
\end{tabular}
\end{table*}

\subsection{Ablation Study}
\label{sec:ablation_study}
\begin{figure*}[!t]
\centering
\includegraphics[width=\textwidth]{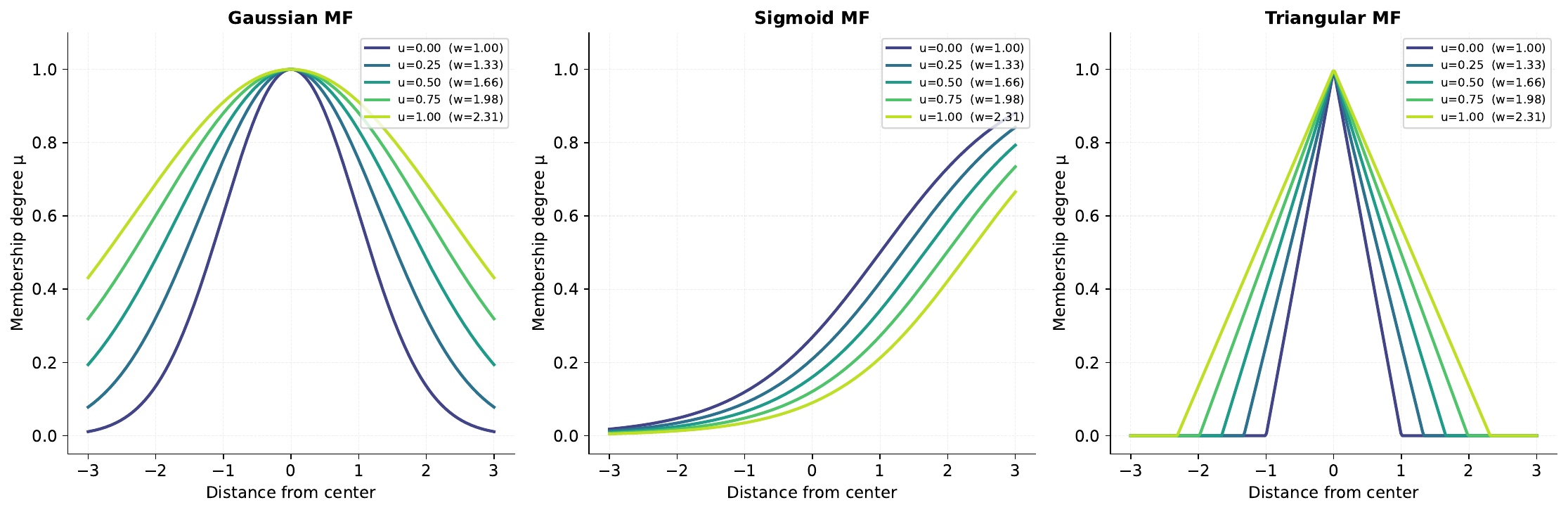}
\caption{Effect of MC Dropout predictive uncertainty on the effective width of the fuzzy membership functions.}
\label{fig:fuzzy_uncertainty}
\end{figure*}

A controlled ablation study was conducted to quantify the contribution of the major HyMFU-Net components, as summarized in Table~\ref{tab:ablation}. The ResNet-50 baseline achieved 96.27\% accuracy, which increased to 97.46\% after introducing Swin-Tiny and feature fusion, highlighting the benefit of combining local CNN features with global attention. Adding the three specialized analysis branches further improved accuracy to 97.78\%, while their gated fusion raised it to 98.10\%, confirming the advantage of adaptive feature selection over direct concatenation. The complete model, incorporating the MC Dropout uncertainty head and fuzzy inference, achieved the highest accuracy of 98.42\%. The corresponding branch activation and uncertainty-adaptive fuzzy behaviour are illustrated in Figs.~\ref{fig:gate_values} and Fig.~\ref{fig:fuzzy_uncertainty}, respectively.

\begin{table*}[!t]
\centering
\caption{Ablation study of the architectural components of the proposed HyMFU-Net.}
\label{tab:ablation}
\renewcommand{\arraystretch}{1.1}
\setlength{\tabcolsep}{5pt}

\begin{tabular}{|l|c|c|c|c|c|c|c|c|c|}
\hline
\textbf{Configuration} &
\textbf{ResNet-50} &
\textbf{Swin-Tiny} &
\textbf{M+G+W} &
\textbf{GF} &
\textbf{FC} &
\textbf{Acc. (\%)} &
\textbf{Prec. (\%)} &
\textbf{Rec. (\%)} &
\textbf{F1 (\%)} \\
\hline
Baseline
& \checkmark & -- & -- & -- & --
& 96.27 & 96.22 & 96.12 & 96.17 \\
\hline
Hybrid Backbone
& \checkmark & \checkmark & -- & -- & --
& 97.46 & 97.40 & 97.30 & 97.34 \\
\hline
+ Specialized Branch
& \checkmark & \checkmark & \checkmark & -- & --
& 97.78 & 97.70 & 97.64 & 97.66 \\
\hline
+ Gated Fusion
& \checkmark & \checkmark & \checkmark & \checkmark & --
& 98.10 & 98.01 & 98.03 & 98.02 \\
\hline
\textbf{Full HyMFU-Net}
& \checkmark & \checkmark & \checkmark & \checkmark & \checkmark
& \textbf{98.42} & \textbf{98.39} & \textbf{98.28} & \textbf{98.33} \\
\hline
\end{tabular}
\end{table*}

\subsection{Computational Analysis}
\label{sec:computational_analysis}
The computational cost of HyMFU-Net was assessed using parameter count, FLOPs, model size, and inference latency, as reported in Table~\ref{tab:computational}. The model contains 56.36M parameters, requires 2.35G FLOPs, occupies 215 MB, and achieves an average inference time of 20.19 ms/image. Although it introduces higher computational cost than standalone ResNet-50 (23.56M parameters, 3.42 ms), the model maintains a practical size and inference time while delivering improved classification performance.

\begin{table}[H]
\centering
\caption{Computational complexity and inference efficiency of HyMFU-Net.}
\label{tab:computational}

\begin{tabular}{|l|c|c|c|}
\hline
\textbf{Model} & \textbf{Params (M)} & \textbf{FLOPs (G)} & \textbf{Inf. (ms)} \\ \hline
ResNet-50 & 23.56 & 0.369 & 3.42 \\ \hline
Swin-Tiny & 27.52 & 0.361 & 9.74 \\ \hline
\textbf{Proposed Hybrid} & \textbf{56.36} & \textbf{2.35*} & \textbf{20.19} \\ \hline
\end{tabular}

\vspace{2pt}
\footnotesize{* Neural FLOPs exclude CPU graph construction; latency is measured end-to-end with on-the-fly graph construction (no precomputed graphs).}
\end{table}

\subsection{Error and Confusion-Matrix Analysis}
\label{sec:error_analysis}
\begin{figure}[!t]
    \centering
    \includegraphics[width=\columnwidth]{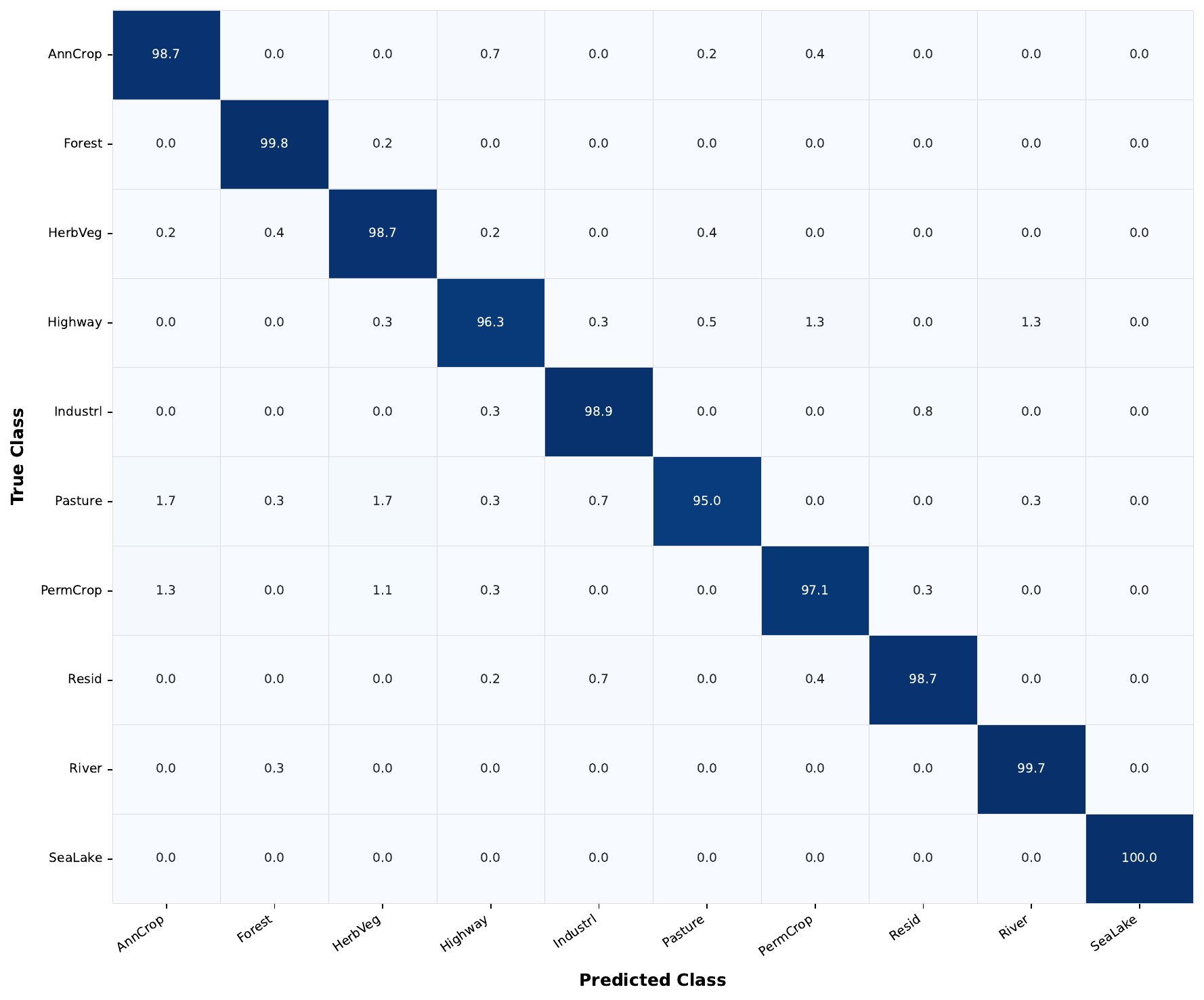}
    \caption{Confusion matrix of the proposed HyMFU-Net on the EuroSAT test set.}
    \label{fig:confusion_matrix}
\end{figure}

The class-wise predictions of HyMFU-Net were further examined using the test-set confusion matrix shown in Fig.~\ref{fig:confusion_matrix}. SeaLake achieved 100\% precision and recall, while River obtained 99.73\% recall, indicating strong class discrimination. The remaining errors were mainly observed between Highway and River and between Pasture and Herbaceous Vegetation, which may be attributed to their overlapping spectral and spatial characteristics. Compared with the baseline, the specialized analysis branches reduced these confusions, while MC Dropout yielded higher normalized entropy for misclassified samples ($u\approx0.101$) than correctly classified samples ($u\approx0.002$), demonstrating the model's ability to reflect increased uncertainty in ambiguous predictions.

\section{Conclusion and Future Work}
\label{sec:conclusion}
In this work, we presented HyMFU-Net, a hybrid framework for land-cover classification from multispectral satellite imagery. The model combines ResNet-50 and Swin-Tiny to capture complementary local and global features, while morphological, graph, and wavelet branches enrich the learned representations. A sigmoid-based gating mechanism adaptively fuses these features, and MC Dropout with a fuzzy inference classifier provides uncertainty-aware prediction. On EuroSAT, HyMFU-Net achieved 98.42\% overall accuracy, with ablation results confirming the effectiveness of its major components. Future work will investigate cross-geographical and multi-season datasets and develop lightweight variants to reduce the 56.36M parameters for large-scale and real-time deployment.


\begin{thebibliography}{00}

\bibitem{b1} P. Helber, B. Bischke, A. Dengel, and D. Borth, ``EuroSAT: A novel dataset and deep learning benchmark for land use and land cover classification,'' \emph{IEEE J. Sel. Topics Appl. Earth Observ. Remote Sens.}, vol. 12, no. 7, pp. 2217--2226, Jul. 2019.

\bibitem{b2} X. X. Zhu, D. Tuia, L. Mou, G.-S. Xia, L. Zhang, F. Xu, and F. Fraundorfer, ``Deep learning in remote sensing: A comprehensive review and list of resources,'' \emph{IEEE Geosci. Remote Sens. Mag.}, vol. 5, no. 4, pp. 8--36, Dec. 2017.

\bibitem{b3} K. He, X. Zhang, S. Ren, and J. Sun, ``Deep residual learning for image recognition,'' in \emph{Proc. IEEE Conf. Comput. Vis. Pattern Recognit. (CVPR)}, Jun. 2016, pp. 770--778.

\bibitem{b4} A. Dosovitskiy, L. Beyer, A. Kolesnikov, D. Weissenborn, X. Zhai, T. Unterthiner, M. Dehghani, M. Minderer, G. Heigold, S. Gelly, J. Uszkoreit, and N. Houlsby, ``An image is worth 16x16 words: Transformers for image recognition at scale,'' in \emph{Proc. Int. Conf. Learn. Represent. (ICLR)}, 2021.

\bibitem{b5} Z. Liu, Y. Lin, Y. Cao, H. Hu, Y. Wei, Z. Zhang, S. Lin, and B. Guo, ``Swin Transformer: Hierarchical vision transformer using shifted windows,'' in \emph{Proc. IEEE/CVF Int. Conf. Comput. Vis. (ICCV)}, Oct. 2021, pp. 9992--10002.

\bibitem{b6} K. P. Swain, S. R. Nayak, S. K. Swain, and U. Sinha, ``HyMAF-Net: A region-aware multi-agent fusion attention transformer for multiclass brain tumor classification,'' \emph{Biomed. Signal Process. Control}, vol. 127, Art. no. 111010, 2026.

\bibitem{b7} K. J. Patra, J. Mishra, and S. R. Nayak, ``Federated transformer-enhanced MobileNet V2 for decentralized polyp detection in colonoscopy images,'' \emph{Int. J. Image, Graphics Signal Process.}, vol. 18, no. 4, pp. 121--138, Aug. 2026.

\bibitem{b8} R. Achanta, A. Shaji, K. Smith, A. Lucchi, P. Fua, and S. S\"{u}sstrunk, ``SLIC superpixels compared to state-of-the-art superpixel methods,'' \emph{IEEE Trans. Pattern Anal. Mach. Intell.}, vol. 34, no. 11, pp. 2274--2282, Nov. 2012.

\bibitem{b9} P. Veli\v{c}kovi\'{c}, G. Cucurull, A. Casanova, A. Romero, P. Li\`{o}, and Y. Bengio, ``Graph attention networks,'' in \emph{Proc. Int. Conf. Learn. Represent. (ICLR)}, 2018.

\bibitem{b10} S. G. Mallat, ``A theory for multiresolution signal decomposition: The wavelet representation,'' \emph{IEEE Trans. Pattern Anal. Mach. Intell.}, vol. 11, no. 7, pp. 674--693, Jul. 1989.

\bibitem{b11} Y. Gal and Z. Ghahramani, ``Dropout as a Bayesian approximation: Representing model uncertainty in deep learning,'' in \emph{Proc. Int. Conf. Mach. Learn. (ICML)}, Jun. 2016, pp. 1050--1059.

\bibitem{b12} T. Takagi and M. Sugeno, ``Fuzzy identification of systems and its applications to modeling and control,'' \emph{IEEE Trans. Syst., Man, Cybern.}, vol. SMC-15, no. 1, pp. 116--132, Jan. 1985.

\bibitem{b13} K. Simonyan and A. Zisserman, ``Very deep convolutional networks for large-scale image recognition,'' in \emph{Proc. Int. Conf. Learn. Represent. (ICLR)}, 2015.

\bibitem{b14} G. Huang, Z. Liu, L. van der Maaten, and K. Q. Weinberger, ``Densely connected convolutional networks,'' in \emph{Proc. IEEE Conf. Comput. Vis. Pattern Recognit. (CVPR)}, Jul. 2017, pp. 2261--2269.

\bibitem{b15} M. Sandler, A. Howard, M. Zhu, A. Zhmoginov, and L.-C. Chen, ``MobileNetV2: Inverted residuals and linear bottlenecks,'' in \emph{Proc. IEEE Conf. Comput. Vis. Pattern Recognit. (CVPR)}, Jun. 2018, pp. 4510--4520.

\bibitem{b16} M. Tan and Q. V. Le, ``EfficientNet: Rethinking model scaling for convolutional neural networks,'' in \emph{Proc. Int. Conf. Mach. Learn. (ICML)}, Jun. 2019, pp. 6105--6114.

\bibitem{b17} H. Touvron, M. Cord, M. Douze, F. Massa, A. Sablayrolles, and H. J\'{e}gou, ``Training data-efficient image transformers and distillation through attention,'' in \emph{Proc. Int. Conf. Mach. Learn. (ICML)}, Jul. 2021, pp. 10347--10357.

\bibitem{b18} W. Wang, E. Xie, X. Li, D.-P. Fan, K. Song, D. Liang, T. Lu, P. Luo, and L. Shao, ``Pyramid vision transformer: A versatile backbone for dense prediction without convolutions,'' in \emph{Proc. IEEE/CVF Int. Conf. Comput. Vis. (ICCV)}, Oct. 2021, pp. 548--558.

\bibitem{b19} S. Mehta and M. Rastegari, ``MobileViT: Light-weight, general-purpose, and mobile-friendly vision transformer,'' in \emph{Proc. Int. Conf. Learn. Represent. (ICLR)}, 2022.

\bibitem{b20} A. Sukumar, A. Anil, V. V. V. Sajith, V. Sowmya, M. Krichen, and V. Ravi, ``Influence of spectral bands on satellite image classification using vision transformers,'' in \emph{Evolution in Computational Intelligence} (Smart Innovation, Systems and Technologies, vol. 326), Singapore: Springer, 2023, pp. 243--251.

\bibitem{b21} A. Temenos, N. Temenos, M. Kaselimi, A. Doulamis, and N. Doulamis, ``Interpretable deep learning framework for land use and land cover classification in remote sensing using SHAP,'' \emph{IEEE Geosci. Remote Sens. Lett.}, vol. 20, Art. no. 8500105, pp. 1--5, 2023.

\bibitem{b22} B. Saricayir and C. Ozcan, ``EfficientNet deep learning model for satellite image classification using the EuroSAT dataset,'' in \emph{CEUR Workshop Proc.}, vol. 3988, paper 13, 2025.

\bibitem{b23} T. Shinde and A. S. Vuai, ``Efficient land-cover image classification via mixed bit-precision quantization,'' in \emph{Proc. ICLR Workshop Mach. Learn. Remote Sens.}, 2025.

\bibitem{b24} V. S. Sakila, R. Sujeetha, S. V. Ramanathan, M. A. Raj, and B. P. Regin, ``A benchmark comparison of Simple CNN, ResNet-50, and EfficientNet for image classification,'' \emph{Arch. Tech. Sci.}, vol. 33, no. 2, pp. 535--547, Oct. 2025.

\bibitem{b25} M. Khan, A. Hanan, M. Kenzhebay, M. Gazzea, and R. Arghandeh, ``Transformer-based land use and land cover classification with explainability using satellite imagery,'' \emph{Sci. Rep.}, vol. 14, no. 1, Art. no. 16744, Jul. 2024.

\end{thebibliography}
\end{document}